\documentclass[11pt]{article}

\usepackage{acl}

\usepackage{times}
\usepackage{latexsym}

\usepackage{colortbl}
\usepackage{graphics}

\usepackage[T1]{fontenc}

\usepackage[utf8]{inputenc}

\usepackage{microtype}

\usepackage{inconsolata}

\usepackage{graphicx}

\usepackage{xspace}
\usepackage{booktabs}
\usepackage{multirow}
\usepackage{amssymb}
\usepackage{xcolor}
\usepackage{subcaption}
\usepackage{nameref}
\usepackage{enumitem}
\usepackage{empheq, bm}
\usepackage{listings}

\usepackage{todonotes}
\usepackage{menukeys}
\usepackage[all]{nowidow}

\definecolor{codegreen}{rgb}{0,0.6,0}
\definecolor{codegray}{rgb}{0.5,0.5,0.5}
\definecolor{codepurple}{rgb}{0.58,0,0.82}
\definecolor{backcolour}{rgb}{0.95,0.95,0.92}
 
\lstdefinestyle{mystyle}{
    backgroundcolor=\color{backcolour},   
    commentstyle=\color{codegreen},
    keywordstyle=\color{magenta},
    numberstyle=\tiny\color{codegray},
    stringstyle=\color{codepurple},
    basicstyle=\ttfamily\scriptsize,
    breakatwhitespace=false,         
    breaklines=true,                 
    captionpos=b,                    
    keepspaces=true,                 
    numbers=left,                    
    numbersep=5pt,                  
    showspaces=false,                
    showstringspaces=false,
    showtabs=false,                  
    tabsize=2
}
 
\usepackage[T1]{fontenc}

\usepackage[utf8]{inputenc}

\usepackage{microtype}

\usepackage{inconsolata}

\usepackage{graphicx}

\usepackage{booktabs}
\usepackage{amssymb}
\usepackage{listings}

\def\tabref#1{Table \ref{#1}}
\def\figref#1{Figure \ref{#1}}
\def\secref#1{Section \ref{#1}}
\def\eqref#1{Eq (\ref{#1})}

\title{cbias: A Unified Toolkit for Benchmarking Contextual Biasing in ASR}

\author{
  Taichi Nishimura$^{1}$ \quad
  Murugan Rajenthiran$^{2}$ \quad
  Clarence Dsouza$^{2}$ \\
  \textbf{
    Amay Trivedi$^{2}$ \quad
    Shota Nakada$^{1}$ \quad
    Jihun Choi$^{1}$
  } \\
  $^{1}$Sony Interactive Entertainment, $^{2}$Sony India Software Centre
}

\begin{document}
\maketitle
\begin{abstract}
In this paper, we propose cbias, an open-source toolkit for reproducible comparison of contextual biasing (CB) methods in automatic speech recognition (ASR). CB improves the recognition of context-specific words using a keyword list. However, existing CB methods are difficult to compare because studies differ in base ASR models, keyword lists, datasets, and evaluation metrics. To address this issue, cbias implements seven representative CB methods spanning four categories, with six methods supported on Whisper-large-v3 and five on Parakeet-CTC-0.6B. We evaluate these methods on LibriSpeech and Contextual Earnings-22 using shared keyword lists and common evaluation metrics. Our experiments reveal that the effectiveness of CB methods depends on the base ASR model, domain, and keyword list size. Methods that work well on LibriSpeech do not necessarily perform well on real-world earnings calls, and improvements in keyword recognition can come at the cost of substantial degradation in non-keyword recognition. Among the evaluated methods, LM shallow fusion consistently improves both overall and biased word error rates across the two ASR models and datasets. cbias also provides a unified API that enables researchers to evaluate new CB methods under the same conditions.
\end{abstract}

\section{Introduction}
\label{sec:intro}

Automatic speech recognition (ASR) has improved substantially in word error rate (WER), driven largely by large Transformer-based models such as Whisper~\cite{radford2023icml} and Parakeet~\cite{rekesh2023asru}.
Although these models now transcribe common words with production-level accuracy, they still struggle with words that rarely appear in their training data, such as domain-specific terms.
Such words often carry key information in an utterance, and even a single recognition error can substantially reduce the usefulness of the transcript.
In many applications, a list of these words is available in advance (e.g., product catalogs and domain-specific terminology lists).
Contextual biasing (CB) \cite{ding2019interspeech,sun2021asru,sudo2024slt,throbeche2025tsd,hou2025interspeech} uses this list at inference time to improve their recognition. We refer to the list as a keyword list and to each word in it as a keyword.

\begin{figure}[t]
    \centering
    \includegraphics[width=\linewidth]{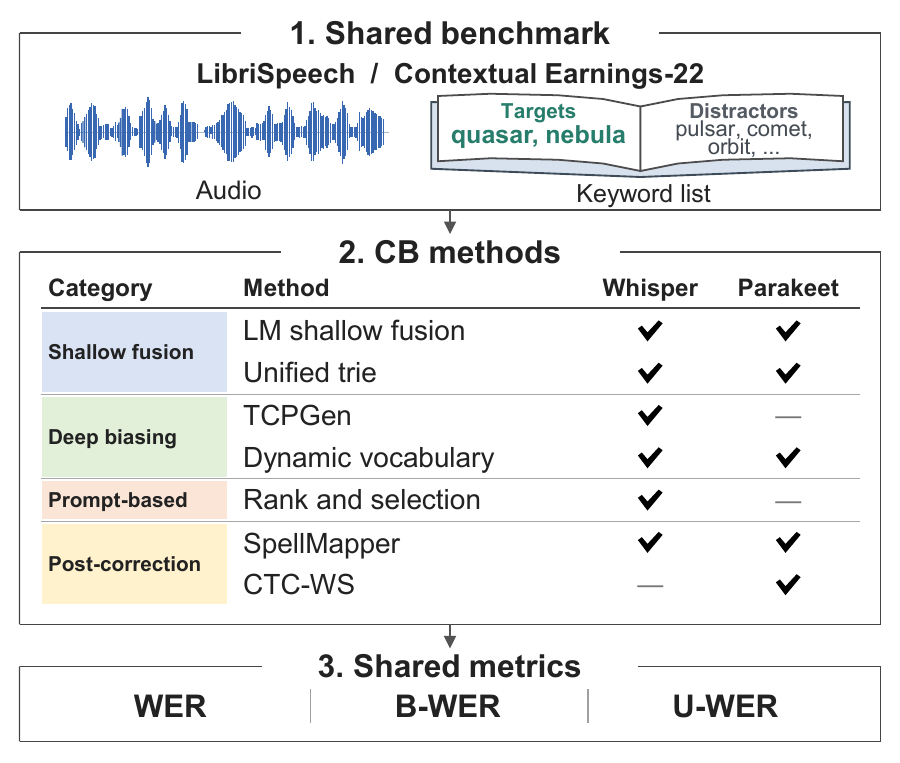}
    \caption{Concept of cbias. Seven representative CB methods are evaluated on two base ASR models using shared datasets, keyword lists, and evaluation metrics, enabling controlled comparison across methods.}
    \label{fig:cbias_overview}
\end{figure}

\begin{table*}[t]
\centering
\caption{Comparison of cbias and the original implementations of the CB methods. LS, CE22, E21, CV, SWC, SPGI, and UL indicate LibriSpeech~\cite{librispeech}, Contextual Earnings-22~\cite{ce22}, Earnings-21~\cite{earing21}, Common Voice~\cite{cv}, Spoken Wikipedia~\cite{spokenwiki}, SPGISpeech~\cite{spgispeech}, and UserLibri~\cite{userlibri}, respectively.}
\label{tab:methods}
\resizebox{\textwidth}{!}{
\begin{tabular}{lccccccc}
\toprule
 & Category & Base ASR model & Public datasets & \#distractors & B/U-WER? & Code? & API? \\
\midrule
LM shallow fusion~\cite{ding2019interspeech}  & SF & RNN-T & In-house only & -- & & & \\
Unified trie~\cite{throbeche2025tsd}          & SF & Zipformer-T & E21, CV & -- & & & \\
TCPGen~\cite{sun2021asru,tcpgen2}             & DB & LSTM AED, Whisper-large-v1 & LS & 200--5000 & & \checkmark & \\
Dynamic vocabulary~\cite{sudo2024slt}         & DB & Conformer AED, RNN-T & LS & 100--1000 & \checkmark & & \\
Rank and selection~\cite{hou2025interspeech}  & PB & Whisper-large-v3-turbo & LS & 100--2000 & & & \\
SpellMapper~\cite{alex2023interspeech}        & PC & Conformer CTC, RNN-T & SWC, SPGI, UL & -- & & \checkmark & \\
CTC-WS~\cite{andrei2024interspeech}        & PC & FastConformer CTC, RNN-T & In-house only & -- & & \checkmark & \\
\midrule
cbias (ours) & All & Whisper-large-v3, Parakeet-CTC-0.6B & LS, CE22 & 100--2000 & \checkmark & \checkmark & \checkmark \\
\bottomrule
\end{tabular}
}
\end{table*}

Many CB methods have been proposed for ASR.
Shallow fusion (SF) methods boost the scores of hypotheses that match keywords during beam search using a prefix trie or a contextual language model \cite{ding2019interspeech,jung2022icassp,throbeche2025tsd}.
Deep biasing (DB) methods incorporate trainable modules into ASR models to exploit information from the keyword list \cite{pundak2018slt,sun2021asru,sudo2024slt}.
More recently, prompt-based (PB) methods leverage the prompting capability of ASR models by inserting keywords into the text prompt \cite{hou2025interspeech,gong2025interspeech}.
Another line of work is post-correction (PC), which corrects ASR outputs after decoding based on the keyword list~\cite{alex2023interspeech,andrei2024interspeech}.

Despite the diversity of existing CB methods, their relative effectiveness remains unclear because experimental conditions vary across studies in four respects.
First, previous studies use different base ASR models, making it difficult to separate the effectiveness of CB methods from that of the underlying ASR models.
Second, datasets and keyword lists differ across studies. Some studies use in-house datasets, while others use public benchmarks such as LibriSpeech~\cite{librispeech}. Even on the same dataset, the construction and size of keyword lists vary across studies.
Third, evaluation metrics are inconsistent. Some studies report keyword precision and recall, while others report biased WER (B-WER) and unbiased WER (U-WER) to measure recognition errors on keywords and non-keywords, respectively~\cite{le2021interspeech}.
Finally, many studies evaluate their methods on a single domain, leaving their generalizability to other domains largely unexplored.
These differences make it difficult for researchers and practitioners to determine which CB method is suitable for their application.

To address these issues, we propose \textit{cbias}, an open-source toolkit for reproducible comparison of CB methods in ASR (\figref{fig:cbias_overview}).
cbias provides a unified experimental framework with shared base ASR models, keyword lists, datasets, and evaluation metrics.
Specifically, it implements seven representative CB methods with six methods supported on Whisper-large-v3 and five on Parakeet-CTC-0.6B.
These models represent two distinct ASR architectures: autoregressive encoder-decoder and non-autoregressive Connectionist Temporal Classification (CTC) models~\cite{alex2006icml}.
The weights of the base ASR models are kept frozen, and methods requiring training update only their additional modules.

Based on this, we evaluate the CB methods on LibriSpeech~\cite{librispeech} with the keyword lists of \citet{le2021interspeech} and on Contextual Earnings-22~\cite{ce22}, and report WER, B-WER, and U-WER.

Our experiments reveal that the relative effectiveness of CB methods varies across base ASR models and domains.
Methods that perform well on LibriSpeech do not necessarily retain their advantages on real-world earnings calls,
and improvements in keyword recognition can come at the cost of substantial degradation in non-keyword recognition. These findings highlight the importance of evaluating CB methods under diverse yet controlled experimental conditions. In addition to benchmarking existing methods, cbias provides a unified and extensible API that enables researchers to evaluate new CB methods under the same experimental conditions.
The source code, trained checkpoints, keyword lists, and decoding results are publicly available under Apache-2.0.\footnote{We will release cbias after approval of the internal workflow. Stay tuned.}

\section{Highlights of cbias}

In this section, we highlight three key features of cbias: controlled comparison, relation to existing speech toolkits, and extensibility.

\subsection{Controlled comparison}

\tabref{tab:methods} shows a comparison of cbias and the original implementations of CB methods. Previous methods use different base ASR models, datasets, metrics, and experimental setups, such as the number of distractors. Even the three methods evaluated on LibriSpeech use different base ASR models, which makes it unclear whether the gains reported in each paper come from the CB method or from the base ASR model.
Only TCPGen, SpellMapper, and CTC-WS have public code. We re-implemented the other four methods from their papers and adapted six of the seven methods to frozen Whisper-large-v3 and five to frozen Parakeet-CTC-0.6B, which none of the original papers used.

cbias reduces these differences by providing a shared experimental framework.
For each base ASR model, all supported CB methods are evaluated using the same frozen base ASR model, datasets, and keyword lists. In addition, WER, B-WER, and U-WER are computed using the same scoring script.
This enables researchers to investigate the relative effectiveness of different methods.

For reproducibility, cbias provides a recipe (\texttt{run.sh}) for each CB method in the style of ESPnet~\cite{espnet}, together with the keyword lists, trained checkpoints, and outputs.

\subsection{Relation to existing speech toolkits}

Existing speech toolkits, such as NeMo~\cite{nemo}, ESPnet~\cite{espnet}, icefall~\cite{icefall}, and WeNet~\cite{wenet}, provide various tools for developing ASR and CB methods.
While these toolkits provide valuable building blocks for CB, comparing methods across different categories and ASR architectures still requires substantial implementation effort.
Rather than developing another general-purpose ASR toolkit, cbias focuses on integrating existing CB methods, pretrained ASR models, and benchmarks into a unified and extensible experimental framework.

\subsection{Extensibility}

cbias is designed to enable users to easily experiment with existing CB methods and evaluate new ones.
It provides a unified API that abstracts differences in the underlying ASR models and CB implementations.

Listing~\ref{listing:api} shows an example of using cbias. \texttt{cbias.list\_methods()} returns the available CB methods. \texttt{cbias.load()} loads a base ASR model together with a CB method, whose hyperparameters are specified as keyword arguments. \texttt{asr.transcribe()} transcribes a batch of audio files with their corresponding keyword lists, and \texttt{cbias.evaluate()} computes WER, B-WER, and U-WER on a specified dataset.
With this unified interface, users can switch between ASR models and CB methods without modifying their inference or evaluation pipelines.
Furthermore, a new CB method can be integrated by implementing the common interface, allowing it to be evaluated against existing methods under the same conditions.

\begin{figure}
\begin{lstlisting}[language=Python, numbers=none,
  basicstyle=\ttfamily\scriptsize,
  columns=fullflexible, breaklines=false,
  caption={Example usage of the cbias API.}, label={listing:api}]
import cbias

# print a list of CB methods
cbias.list_methods()

# model load and inference
asr = cbias.load("parakeet", method="lm_shallow_fusion", 
                 weight=8.0)
text = asr.transcribe("example/test1.wav",
                      key_words=["Solon", "Critias"])
texts = asr.transcribe(["example/test1.wav", 
                        "example/test2.wav"],
                      key_words=[["Solon", "Critias"],
                                 ["clause", "superfluous"]])

# evaluation
metrics = cbias.evaluate(asr, dataset="ce22", split="test")
\end{lstlisting}
\end{figure}

\begin{figure*}[t]
    \centering
    \includegraphics[width=\linewidth]{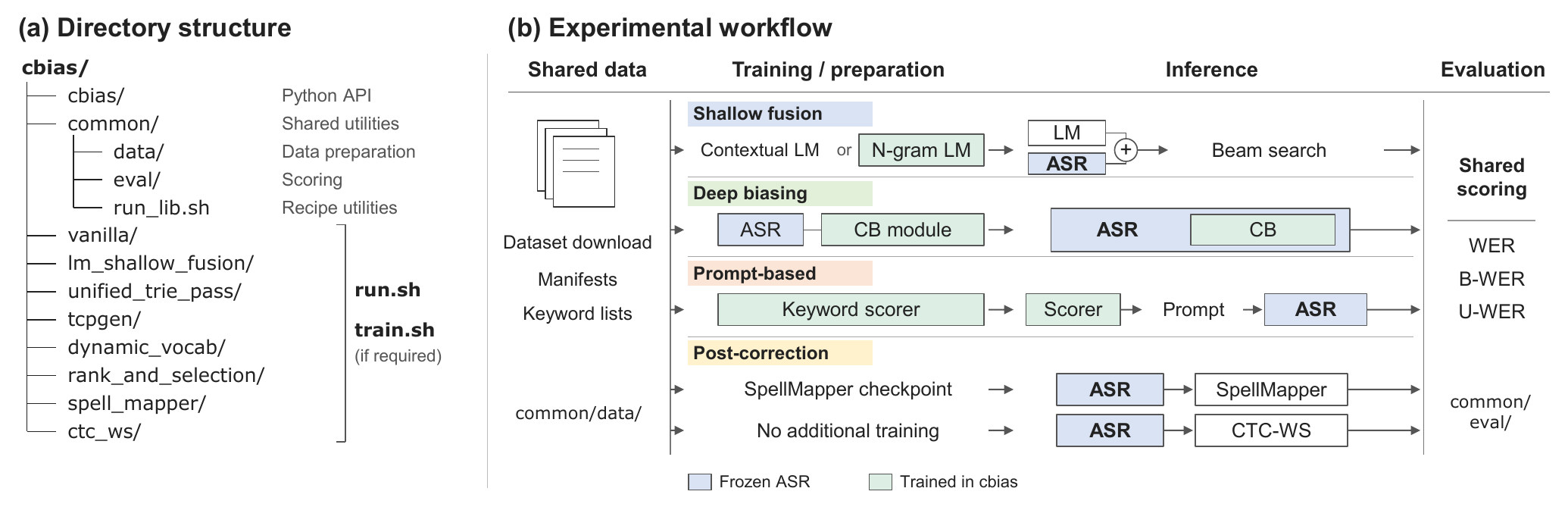}
    \caption{Architecture of cbias. (a) Directory structure. Each CB method has its own directory, and \texttt{common/} provides shared utilities. (b) Experimental workflow. Data preparation and scoring are shared across CB methods, while training and inference are specific to each category.}
    \label{fig:cbias_architecture}
\end{figure*}

\section{Architecture of cbias}

\subsection{System overview}

\figref{fig:cbias_architecture} shows the directory structure and experimental workflow of cbias.
Each CB method is organized in a separate directory with
its own execution script (\texttt{run.sh}) and, when required,
a training script (\texttt{train.sh}).
The \texttt{common/} directory provides shared utilities for data preparation, experiment execution, and evaluation. The \texttt{cbias/} directory provides the unified Python API.
While data preparation and evaluation are shared across CB methods, training and inference are method-specific.
This design allows each CB method to be developed independently
while maintaining consistent experimental conditions.

\subsection{Base ASR models}

cbias supports two base ASR models: Whisper-large-v3~\cite{radford2023icml} and Parakeet-CTC-0.6B~\cite{rekesh2023asru}. We chose these models because they are widely used and have two different decoding paradigms: Whisper-large-v3 is an autoregressive attention-based encoder-decoder model, while Parakeet-CTC-0.6B is a CTC-based non-autoregressive model.

\subsection{CB methods}

cbias implements seven CB methods, which we describe below by category. Implementation details are shown in \secref{sec:appendix-impl}.

\paragraph{Shallow fusion (SF).}
cbias implements two SF methods: LM shallow fusion~\cite{ding2019interspeech} and unified trie~\cite{throbeche2025tsd}.
SF methods incorporate contextual information by adjusting hypothesis scores during beam search without modifying the base ASR model. However, they cannot recover hypotheses whose scores are too low to remain in the beam even with the bonus.

LM shallow fusion represents the keyword list as a contextual LM over subwords and gives a bonus to hypotheses that match a keyword prefix, cancelling the bonus when the match fails.
Unified trie integrates the n-grams of a word-level 3-gram LM and the keywords into a single Aho-Corasick trie~\cite{aho} at the subword level, allowing both sources of information to be incorporated in a single decoding pass.

\paragraph{Deep biasing (DB).}
cbias implements two DB methods: TCPGen~\cite{sun2021asru} and Dynamic vocabulary~\cite{sudo2024slt}.
They introduce trainable modules into the ASR model to inject the keyword list information.

TCPGen constructs a prefix tree from the keyword list and uses a pointer generator to copy subwords from the tree during decoding. Dynamic vocabulary instead represents each keyword as a single token that is dynamically added to the output vocabulary at inference time.
Note that TCPGen is evaluated only on Whisper-large-v3 in this work because it assumes auto-regressive models.

\paragraph{Prompt-based method (PB).}
cbias implements Rank and selection~\cite{hou2025interspeech}.
PB methods incorporate contextual information by inserting keywords into the text prompt of the base ASR model.
However, the number of keywords that can be included is limited by the max prompt length.

Rank and selection addresses this issue by ranking keywords according to their relevance to the input audio using a lightweight keyword scorer, and inserting only the top-ranked keywords into the prompt. In cbias, we train the keyword scorer following the original paper. This method is supported only on Whisper-large-v3 because Parakeet-CTC-0.6B does not accept text prompts.

\paragraph{Post-correction (PC).}
cbias implements two methods: SpellMapper~\cite{alex2023interspeech} and CTC-WS~\cite{andrei2024interspeech}. They incorporate contextual information by correcting the output of the base ASR model, without modifying the base model or its decoding process.

SpellMapper retrieves candidate keywords using n-gram mappings between incorrect and correct spellings, and uses a non-autoregressive BERT-based model~\cite{bert} to determine which spans in the ASR output should be replaced with the candidates.
We use the pretrained checkpoint released by the original authors through NeMo, without additional training.

In contrast to SpellMapper, which relies solely on the recognized text, CTC-WS uses acoustic information from the CTC output. It constructs a context graph from the keyword list and detects candidate keywords using CTC log-probabilities. The detected keywords are filtered based on their scores and merged with the greedy decoding results according to their temporal alignment. CTC-WS requires no additional training and is supported only on Parakeet-CTC-0.6B in cbias.

\subsection{Datasets and keyword lists}

cbias evaluates CB methods on two English datasets: LibriSpeech~\cite{librispeech} and Contextual Earnings-22~\cite{ce22}.
LibriSpeech consists of read speech from audiobooks and is a widely used benchmark for CB, whereas Contextual Earnings-22 consists of spontaneous speech from real-world earnings calls containing many domain-specific terms.

\paragraph{LibriSpeech.}
We use test-clean and test-other with the keyword lists of \citet{le2021interspeech}. For each utterance, the target keywords are the rare words in its reference transcript, where rare words are defined as words outside the 5,000 most frequent words in the training set. The keyword list consists of these target keywords and $N$ distractors randomly sampled from the rare words in the training vocabulary. We evaluate four distractor sizes, $N \in \{100, 500, 1000, 2000\}$, to investigate the robustness of CB methods as the keyword list grows.

\paragraph{Contextual Earnings-22.}
We use 15-second clips extracted from Earnings-22~\cite{earnings22} around keyword mentions. The keywords are named entities, such as company, product, and person names, extracted from each call using an LLM and manually reviewed by the original dataset authors. We use the test split of 772 clips for evaluation. Following the original paper, we evaluate two keyword list settings: local and global. In the local setting, the keyword list contains only the keywords appearing in the clip. In the global setting, the keyword list contains all keywords extracted from the corresponding call. Keywords that do not appear in the clip therefore serve as natural distractors.

\subsection{Evaluation metrics}

Following \citet{le2021interspeech}, we report WER, B-WER, and U-WER, computed with the same scoring script for all CB methods and base ASR models. Hypotheses and reference transcripts are normalized with the \texttt{EnglishTextNormalizer} of Whisper~\cite{radford2023icml}. For Contextual Earnings-22, we report B-WER and U-WER instead of the keyword F-score used in the original paper~\cite{ce22} so that the two datasets share the same metrics.

\section{Experiments}

\subsection{Experimental setup}

We evaluate all CB methods supported by each base ASR model.
The hyperparameters of each method are tuned on the dev-other split of LibriSpeech, except for CTC-WS, which uses the default values of NeMo.
TCPGen, Dynamic vocabulary, and the scorer of Rank and selection are trained on LibriSpeech-960~\cite{librispeech} with the base ASR model frozen, and the word-level LM of unified trie is trained on the LibriSpeech LM corpus. We apply all methods to Contextual Earnings-22 without retuning or retraining to investigate their generalizability to an unseen domain.

\begin{table*}[t]
\centering
\caption{Results on LibriSpeech with $N=1000$ and on the test split of Contextual Earnings-22 (\%). Bold indicates the best result among the CB methods for each base ASR model.}
\label{tab:results}
\resizebox{0.82\textwidth}{!}{
\begin{tabular}{llcccccccccccc}
\toprule
 & & \multicolumn{6}{c}{LibriSpeech ($N=1000$)} & \multicolumn{6}{c}{Contextual Earnings-22} \\
\cmidrule(lr){3-8}\cmidrule(lr){9-14}
 & & \multicolumn{3}{c}{test-clean} & \multicolumn{3}{c}{test-other} & \multicolumn{3}{c}{Local} & \multicolumn{3}{c}{Global} \\
\cmidrule(lr){3-5}\cmidrule(lr){6-8}\cmidrule(lr){9-11}\cmidrule(lr){12-14}
Base ASR model & Method & WER & U-WER & B-WER & WER & U-WER & B-WER & WER & U-WER & B-WER & WER & U-WER & B-WER \\
\midrule
\multirow{7}{*}{Whisper-large-v3}
 & No biasing & 2.00 & 1.23 & 8.02 & 3.72 & 2.34 & 15.41 & 15.19 & 13.56 & 38.41 & 15.19 & 13.56 & 38.41 \\
 & LM shallow fusion & 1.76 & 1.28 & 5.53 & 3.07 & \textbf{2.18} & 10.55 & 14.56 & \textbf{13.28} & 32.87 & \textbf{14.53} & \textbf{13.27} & 32.52 \\
 & Unified trie & 1.70 & 1.29 & 4.96 & 3.26 & 2.37 & 10.71 & 16.92 & 15.32 & 39.81 & 16.90 & 15.29 & 39.81 \\
 & TCPGen & 1.69 & 1.17 & 5.71 & 3.28 & 2.29 & 11.62 & 15.24 & 13.94 & 33.74 & 15.96 & 14.55 & 36.08 \\
 & Dynamic vocabulary & 1.60 & 1.34 & \textbf{3.61} & 3.24 & 2.50 & 9.44 & 14.72 & 13.43 & 33.10 & 15.64 & 14.30 & 34.85 \\
 & Rank and selection & \textbf{1.47} & \textbf{1.16} & 3.86 & \textbf{3.06} & 2.46 & \textbf{8.17} & 18.51 & 17.52 & 32.63 & 21.67 & 21.63 & \textbf{22.24} \\
 & SpellMapper & 2.29 & 1.95 & 4.95 & 3.83 & 3.03 & 10.64 & \textbf{14.23} & 13.48 & \textbf{24.93} & 14.57 & 13.80 & 25.63 \\
\midrule
\multirow{6}{*}{Parakeet-CTC-0.6B}
 & No biasing & 1.87 & 0.98 & 8.82 & 3.76 & 1.99 & 18.74 & 18.58 & 15.59 & 61.35 & 18.58 & 15.59 & 61.35 \\
 & LM shallow fusion & \textbf{1.18} & \textbf{1.06} & 2.14 & 2.56 & \textbf{2.10} & 6.46 & 17.00 & 15.37 & 40.28 & 17.23 & 15.63 & 40.11 \\
 & Unified trie & 1.70 & 1.25 & 5.25 & 3.19 & \textbf{2.10} & 12.41 & 18.27 & 15.58 & 56.68 & 18.32 & 15.63 & 56.63 \\
 & Dynamic vocabulary & 1.51 & 1.46 & \textbf{1.92} & 2.77 & 2.52 & \textbf{4.94} & 17.54 & 15.43 & 47.69 & 18.03 & 15.82 & 49.62 \\
 & SpellMapper & 2.08 & 1.69 & 5.20 & 3.70 & 2.72 & 11.96 & 17.39 & 15.36 & 46.41 & 17.72 & 15.70 & 46.58 \\
 & CTC-WS & 1.24 & 1.13 & 2.07 & \textbf{2.50} & 2.12 & 5.69 & \textbf{15.98} & \textbf{15.21} & \textbf{26.97} & \textbf{16.02} & \textbf{15.18} & \textbf{27.96} \\
\bottomrule
\end{tabular}
}
\end{table*}

\begin{figure*}[t]
    \centering
    \includegraphics[width=0.82\linewidth]{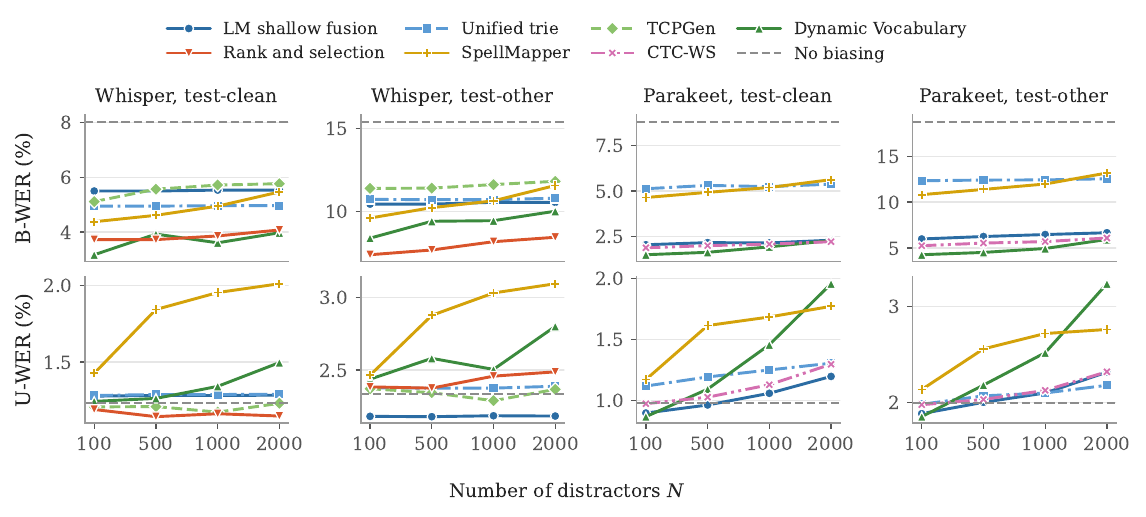}
    \caption{B-WER (top) and U-WER (bottom) on LibriSpeech with different numbers of distractors $N$. Each point of Dynamic vocabulary on Whisper-large-v3 is a different model trained for that $N$. CTC-WS runs on greedy CTC decoding, whereas No biasing on Parakeet-CTC-0.6B uses beam search with a beam size of 5.}
    \label{fig:performance_change}
\end{figure*}

\subsection{Results}

\paragraph{Results on LibriSpeech with $N=1000$.}
\tabref{tab:results} shows the results on LibriSpeech with $N=1000$. No single method performs best across base ASR models, test splits, and evaluation metrics. On Whisper-large-v3, Rank and selection achieves the lowest WER on test-clean and a WER comparable to LM shallow fusion on test-other, and Dynamic vocabulary and Rank and selection achieve the lowest B-WER on test-clean and test-other, respectively.
On Parakeet-CTC-0.6B, Dynamic vocabulary achieves the lowest B-WER on both splits but increases U-WER from 0.98\% to 1.46\% on test-clean, while LM shallow fusion and CTC-WS achieve the lowest WER on test-clean and test-other, respectively.
The two SF methods reduce B-WER in all settings with relatively small changes in U-WER. SpellMapper also reduces B-WER, but it increases U-WER in all settings and results in higher WER than the baseline in three of the four settings. TCPGen reduces B-WER from 8.02\% to 5.71\% on test-clean and from 15.41\% to 11.62\% on test-other while slightly reducing U-WER (see Appendix~\ref{sec:appendix-analysis} for its training lists).

\paragraph{Robustness to distractors.}
\figref{fig:performance_change} shows how B-WER and U-WER change as $N$ increases. The two SF methods, TCPGen, and CTC-WS keep B-WER relatively stable across $N$, although the U-WER of CTC-WS increases moderately (from 0.98\% to 1.30\% on test-clean). Dynamic vocabulary achieves low B-WER, but its U-WER increases with $N$, especially on Parakeet-CTC-0.6B. Both B-WER and U-WER of SpellMapper also generally increase with $N$.

\paragraph{Results on Contextual Earnings-22.}
On Contextual Earnings-22, the B-WER reductions are smaller than on LibriSpeech, and the ranking of CB methods changes. Among the methods that also improve WER, the largest relative B-WER reduction is 35\% on Whisper-large-v3 (SpellMapper) and 56\% on Parakeet-CTC-0.6B (CTC-WS), compared with 55\% and 78\% on LibriSpeech test-clean with $N=1000$.
SpellMapper, which increases WER in most settings on LibriSpeech, achieves the lowest WER and B-WER on Whisper-large-v3 in the local setting, and CTC-WS achieves the lowest WER and B-WER on Parakeet-CTC-0.6B in both settings. In contrast, unified trie increases both WER and B-WER on Whisper-large-v3, and TCPGen reduces B-WER but slightly increases WER. LM shallow fusion is the only method that improves WER and B-WER in all settings of both datasets on both base ASR models.
Rank and selection achieves the lowest B-WER of 22.24\% in the global setting on Whisper-large-v3 but increases U-WER from 13.56\% to 21.63\%, mostly due to deletions, which suggests that the prompt makes Whisper skip parts of the speech (see also Appendix~\ref{sec:appendix-analysis}).

\section{Conclusion}
We proposed cbias, a toolkit for reproducible comparison of CB methods in ASR. Our experiments showed that the effectiveness of CB methods depends on the base ASR model, domain, and number of distractors, which highlights the need to evaluate both keyword and non-keyword recognition. Only LM shallow fusion improved WER and B-WER in all settings on both base ASR models. We plan to extend cbias to more ASR models, CB methods, datasets, and languages.

\section*{Acknowledgements}
We used Claude Code (Claude Opus 5.5) to implement parts of the toolkit and produce the demo video, and improve the English. The authors reviewed all generated code and text; all results come from runs of the toolkit.

\bibliography{custom}

\clearpage
\appendix

\begin{table*}[t]
\centering
\small
\resizebox{\textwidth}{!}{
\begin{tabular}{cccccc}
\toprule
Method & ASR & Trained component & Training data & Decoding & Biasing hyperparameters \\
\midrule
No biasing          & W, P & -- & -- & Beam 5 & -- \\
LM shallow fusion   & W, P & -- & -- & Beam 5 & $\lambda = 2.0$ (W), $8.0$ (P) \\
Unified trie        & W, P & Word 3-gram LM & LS LM corpus & Beam 5 & $\alpha_\text{in}/\alpha_\text{out} = 3.0/6.0$ (W), $9.0/5.0$ (P) \\
TCPGen              & W    & TCPGen modules & LS-960$^\ddagger$ & Beam 5 (patience 2) & -- \\
Dynamic vocabulary  & W    & Phrase encoder, heads (5.8M) & LS-960 & Beam 5 & $\mu = 0.3$ \\
                    & P    & Phrase encoder, heads, self-cond.\ (10.3M) & LS-960 & Greedy & $\mu = 0.1$ \\
Rank and selection  & W    & Keyword scorer & LS-960 & Beam 5$^\dagger$ & Top 50, $\le$223 prompt tokens \\
SpellMapper         & W, P & -- (pretrained) & -- & Beam 5 & -- \\
CTC-WS              & P    & -- & -- & Greedy & Context score 3.0, beam threshold 5.0 \\
\bottomrule
\end{tabular}
}
\caption{Training and decoding settings of each CB method. W and P denote Whisper-large-v3 and Parakeet-CTC-0.6B, respectively. LS-960 denotes LibriSpeech-960. $^\dagger$With Whisper's temperature fallback (temperatures from 0 to 1.0 in steps of 0.2, compression ratio threshold 1.35, log probability threshold $-1.0$), which is used only for Rank and selection. $^\ddagger$With training biasing lists built from the errors of Whisper-large-v3.}
\label{tab:impl}
\end{table*}

\section{Differences from the original implementations}
\label{sec:appendix-impl}

All CB methods in cbias keep the weights of the base ASR model frozen.
The trained modules of Dynamic vocabulary reduce exactly to the base ASR model when the keyword list is empty,
so any change in the output comes from the keyword list.
Table~\ref{tab:impl} summarizes the training and decoding settings.
Hyperparameters were tuned on LibriSpeech dev-other and applied to Contextual Earnings-22, except for CTC-WS.
Below, we describe how each method differs from its original implementation.

\paragraph{LM shallow fusion.}
\citet{ding2019interspeech} compile the contextual LM as a weighted finite-state transducer over wordpieces.
Since our keyword lists are flat lists of words, we implement the equivalent prefix trie over subwords directly,
including weight pushing and failure arcs, without OpenFST.
The original work uses RNN-T. For Whisper, we apply the bonuses as a logits processor during beam search.
For Parakeet, we implement CTC prefix beam search with per-prefix bonuses,
because the beam search decoder in NeMo does not expose a hook for them.

\paragraph{Unified trie.}
The original work uses a Zipformer transducer and an in-domain word-level LM.
We instead train a word-level 3-gram LM on the LibriSpeech LM corpus with SRILM
and use the same LM for Contextual Earnings-22.
Keywords inside and outside the LM vocabulary receive separate bonuses ($\alpha_\text{in}$ and $\alpha_\text{out}$).
On Whisper, decoding takes about 30 seconds per utterance on an A100 GPU,
which is much slower than the other methods.

\paragraph{TCPGen.}
We use the original code of \citet{tcpgen2}, which targets Whisper-large-v1, and adapt it to Whisper-large-v3.
We train a single model with keyword lists of 1,000 words and use it for all $N$ and for Contextual Earnings-22.
Instead of the training biasing lists of \citet{tcpgen2}, which were built for Whisper-large-v1, we use the 32,024 words that Whisper-large-v3 misrecognizes on LibriSpeech-960 with an error rate of at least 3\%, as discussed in Appendix~\ref{sec:appendix-analysis}.
We stopped training after 19 epochs, when the validation accuracy had leveled off, and use the model with the best validation accuracy (epoch 17).
We decode with a beam size of 5 and a beam search patience of 2. With the default patience of 1, the beam search of the original code ends as soon as five hypotheses are finished, and short hallucinations such as ``Thank you.'' ended the search early on about 3\% of the Contextual Earnings-22 clips.

\paragraph{Dynamic vocabulary.}
The original work targets Conformer-based AED and RNN-T models trained jointly with the biasing modules.
For Whisper, we feed phrase subwords through the frozen token embedding table of Whisper
and concatenate the phrase logits with those of the frozen output layer.
We train one model for each $N$ and use the model trained with $N=100$ for Contextual Earnings-22.
For Parakeet, which has no decoder, the phrase logits are concatenated with those of the frozen CTC head.
We also add the self-conditioning of DYNAC~\citep{sudo2025interspeech} after encoder layers 6, 12, and 18,
and train a single model for all $N$.

\paragraph{Rank and selection.}
The original work uses Whisper-large-v3-turbo, whereas we use Whisper-large-v3.
Following the original method, the scorer compares the encoder features of the input audio
with those of synthesized keyword speech. We synthesize keyword speech with Qwen3-TTS and train the scorer on LibriSpeech-960, whereas the original work uses edge-tts and LibriSpeech train-clean-100.
The 50 highest-scoring keywords are inserted into the prompt in ascending order of score.
If the prompt exceeds 223 tokens, the lowest-scoring keywords are removed.

\paragraph{SpellMapper.}
We use the checkpoint released by the original authors through NeMo 1.23 without additional training.
The original work corrects the outputs of Conformer-CTC and RNN-T models,
whereas we also apply it to the outputs of Whisper.

\paragraph{CTC-WS.}
We use the context graph, word spotter, and merge procedure of NeMo 2.7.1.
As in the original work, CTC-WS runs on top of greedy CTC decoding, because the merge needs the frame alignment of the greedy output.
We use the default hyperparameters of the evaluation script of NeMo (context score 3.0, beam threshold 5.0, and CTC alignment token weight 0.6) without tuning.
The original work evaluates in-house FastConformer models, whereas we use Parakeet-CTC-0.6B.
Since the vocabulary of Parakeet-CTC-0.6B consists of lowercase letters and apostrophes, keywords containing digits (e.g., ``DDR5'') are not spotted: dropping the digits would let part of a keyword stand for all of it.

\section{Additional analyses}
\label{sec:appendix-analysis}

\paragraph{Why does the local setting underperform the global setting in Rank and selection?}
Interestingly, Rank and selection achieves a lower B-WER in the global setting than in the local setting.
Since the global lists contain at most 46 keywords, the scorer keeps all of them, and thus this difference
does not come from the ranking. We attribute it to the prompt length: the local lists contain only 1.7
keywords on average, and short prompts are known to be less reliable at steering Whisper, as described in
OpenAI's Whisper prompting guide~\cite{openai}. For clips with a single keyword, the keyword is
recognized as often as without a prompt.

\paragraph{Training lists matter for TCPGen.}
TCPGen is trained with biasing lists that contain the words of each utterance that the base ASR model is likely to misrecognize.
When we reused the lists of \citet{tcpgen2}, which consist of rare words that Whisper-large-v1 misrecognized, TCPGen left B-WER almost unchanged (8.09\% vs.\ 8.02\% on test-clean with $N=1000$, decoded with a beam size of 50 following the original setting).
Whisper-large-v3 already recognizes most of these words correctly, so the model has little incentive to rely on the pointer generator during training.
Rebuilding the lists from the words that Whisper-large-v3 itself misrecognizes on LibriSpeech-960 reduces B-WER to 5.71\%.
This shows that the training lists of DB methods need to be matched to the base ASR model.

\end{document}